%% file: main.tex
\documentclass[conference]{IEEEtran}
\IEEEoverridecommandlockouts

\usepackage[T1]{fontenc}
\usepackage[utf8]{inputenc}
\usepackage{microtype}
\usepackage{inconsolata}
\usepackage{latexsym}
\usepackage{amsmath,amssymb}
\usepackage{graphicx}
\usepackage{booktabs}
\usepackage{array}
\usepackage{tabularx}
\usepackage{multirow}
\usepackage{xcolor}
\usepackage[numbers,sort&compress]{natbib}
\usepackage[hidelinks]{hyperref}
\usepackage{url}
\usepackage{balance}

\usepackage{enumitem}
\setlist[itemize]{leftmargin=*,topsep=2pt,itemsep=1pt,parsep=0pt}

\renewcommand{\paragraph}[1]{\par\vspace{0.4ex plus 0.2ex}\noindent\textbf{#1}\enspace}

\begin{document}

\title{DataAmbigBench: Benchmarking Ambiguity-Aware Reasoning in Data Analytics}

\author{
\IEEEauthorblockN{Ruyu Li\textsuperscript{*}}
\IEEEauthorblockA{\textit{University of Hawaii} \\
liruyu@hawaii.edu}
\and
\IEEEauthorblockN{Qiuyuan Huang\textsuperscript{*}}
\IEEEauthorblockA{\textit{Runergy Alabama Inc.} \\
qhuang224@wisc.edu}
\and
\IEEEauthorblockN{Yifan Wang\textsuperscript{\dag}}
\IEEEauthorblockA{\textit{University of Hawaii} \\
yifanw@hawaii.edu}
\thanks{\textsuperscript{*}Equal Contribution.}%
\thanks{\textsuperscript{\dag}Corresponding author}%
}

\maketitle

\begin{abstract}
Large language models (LLMs) are increasingly used as natural-language
interfaces for data analytics, yet real analytical queries are often
underspecified. Ambiguity can be especially consequential in data
analytics because different interpretations may produce different
numerical values, opposite signs, altered rankings, or contradictory
business and scientific conclusions. For example, ``profit'' may refer to gross profit or net income, while ``Community Board 1''  may refer to different community boards depending on the borough.

We introduce DataAmbigBench, a benchmark for ambiguity-aware reasoning in data analytics. Our main evaluation uses 1,600 ambiguous analytical queries drawn from eight real-world source subsets. Each query is paired with a data context (tables, documents, or statute text), a gold ambiguity dimension, ambiguity-resolving interpretations, and condition-specific answers, yielding 4,462 interpretation--answer pairs. The evaluation
covers eight ambiguity dimensions: metric definition, temporal, unit,
name, perspective, legal scope, event status, and geography. Its source
subsets span financial statements and tables, business transactions,
encyclopedic documents, public-opinion surveys, federal statutes,
and city service records.

The benchmark supports ambiguity detection, condition-given answer
generation, and end-to-end ambiguity resolution. We also evaluate an
open end-to-end setting in which the model receives no explicit hint
that the query may be ambiguous. We evaluate five models from the GPT,
Gemini, and Claude families. When given the resolving condition, the
models achieve mean accuracies ranging from 83.4\% to 94.6\% across
the eight subsets. In the open setting, the rate of returning answers
for multiple interpretations varies substantially across models, from
18.0\% to 62.9\%. On matched model--query pairs, mean answer-only recall
is 74.86\% in the hinted setting and 46.30\% in the open setting.
Data and code are available at \url{https://github.com/Ruyu-Li/DataAmbigBench}.
\end{abstract}

\section{Introduction}
\label{sec:intro}
\input{introduction}

\section{Related Work}
\label{sec:related-work}
\input{related-work}

\section{Dataset Construction and Ambiguity Taxonomy}
\label{sec:dataset}
\input{dataset}

\section{Evaluation}
\label{sec:eval}
\input{eval}

\input{details}

\section{Conclusion}
\label{sec:conclusion}
\input{conclusion}


\section*{Acknowledgments }
\input{ethics}

% ...

\balance 
\bibliographystyle{IEEEtranN}
\bibliography{custom}

\end{document}

%% file: introduction.tex
\begin{figure*}[t]
\centering
\includegraphics[width=\textwidth]{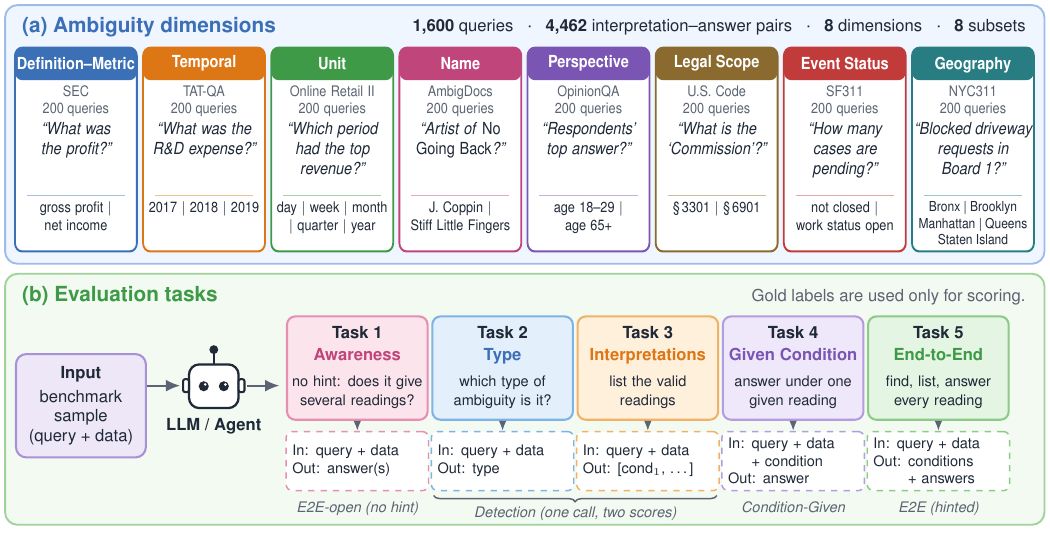}
\caption{Overview of DataAmbigBench. (a) The eight ambiguity dimensions,
their source subsets, and a representative underspecified query with its
resolving interpretations. (b) The evaluation tasks: an LLM receives the
data context and query and is evaluated on whether it surfaces the ambiguity
without being told (Task~1), identifies the ambiguity type and the resolving
conditions (Tasks~2--3), answers under a given condition (Task~4), and resolves
the ambiguity end to end (Task~5).}
\label{fig:overview}
\end{figure*}

Large language models are rapidly becoming front ends for data analytics. Instead of writing SQL queries, spreadsheet formulas, or Python scripts, users increasingly express analytical intent in natural language over tables, financial statements, scientific measurements, and business reports. This shift makes data analysis more accessible, but it also introduces a critical risk: analytical queries are often underspecified, and current LLMs may answer them as if they were fully specified.

Ambiguity has long been recognized as a challenge in question answering. In open-domain QA, an ambiguous question may have multiple plausible answers because it underspecifies an entity, event, time, or relation \citep{min-etal-2020-ambigqa,stelmakh-etal-2022-asqa}. Recent work further studies conditional ambiguous QA and ambiguity clarification for LLMs \citep{li-etal-2025-condambigqa,zhang-etal-2024-clamber}. However, ambiguity in data analytics is qualitatively more dangerous. Analytical queries do not merely ask for facts; they often ask for numbers, comparisons, rankings, aggregates, and derived quantities. When an analytical query is underspecified, different reasonable interpretations can lead to substantially different numerical outputs. A model that silently chooses one interpretation may therefore produce a precise-looking but misleading answer.

Consider the question: ``What was the profit of the company in 2026 Q1?'' In a financial table, ``profit'' may refer to gross profit, operating income, net income, or another accounting metric. These quantities are not interchangeable. In our SEC-derived subset, constructed from the SEC Financial Statement Data Sets \citep{sec-financial-statement-data}, one example maps ``profit'' to both gross profit and net income for the same company and period, yielding 76,762,000 USD versus $-52,957,000$ USD. The difference is not a minor wording issue: one interpretation suggests a positive financial result, while the other indicates a loss. A system that answers only one value without exposing the ambiguity can reverse the user's conclusion.

The same problem arises in city service data. The query ``How many
Blocked Driveway service requests were recorded for Community Board~1
in February 2024?'' leaves the borough unspecified. In our NYC311
subset, the answer is 44 for Manhattan Community Board~1 but 503 for
Queens Community Board~1. Similarly, in a financial table containing
multiple years, ``What was the research and development expense?''
requires a target year to determine the answer.

These examples illustrate a broader problem: ambiguity in data analytics can change the sign of an answer, the scale of a measurement, or which entity ranks first, while the resulting answer still looks authoritative because it is an exact number. An LLM-based analysis system may thus produce a fluent, numerically precise answer while hiding the assumption that determined it.

Despite this risk, existing ambiguous QA benchmarks are not designed for data analytics. Prior datasets primarily focus on open-domain or general QA settings, where ambiguity is often resolved through entity disambiguation, question rewriting, or long-form answer synthesis \citep{min-etal-2020-ambigqa,stelmakh-etal-2022-asqa,li-etal-2025-condambigqa}. Meanwhile, table QA and numerical reasoning benchmarks typically assume that the query is already well specified \citep{pasupat-liang-2015-compositional,zhu-etal-2021-tatqa}. As a result, they do not directly test whether a model can recognize that an analytical query is underspecified, identify the missing analytical condition, and provide answers under all valid interpretations.

\begin{figure}[t]
\centering
\includegraphics[width=\columnwidth]{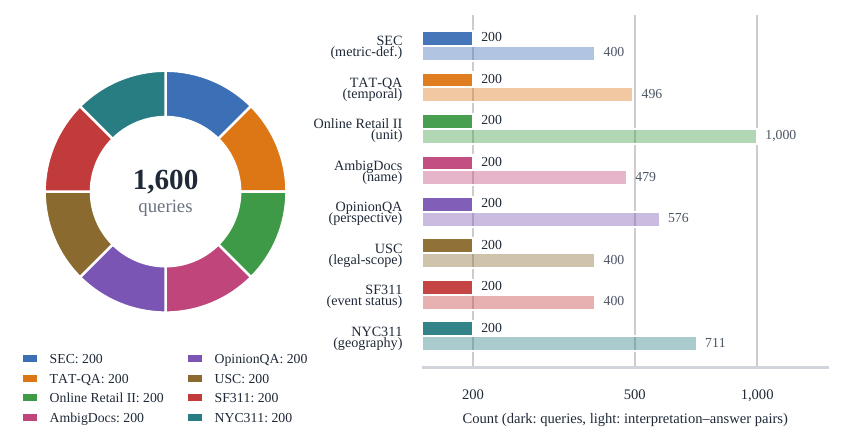}
\caption{Dataset composition by source subset. Each of the eight subsets in
the main evaluation contains 200 queries. The donut chart shows the
distribution of ambiguous queries. In the bar chart (log scale), darker bars
indicate queries and lighter bars indicate interpretation--answer pairs.}
\label{fig:dataset_composition}
\end{figure}

To address this gap, we introduce a benchmark for ambiguity-aware reasoning in data analytics. Our benchmark is constructed from real structured and semi-structured datasets, including financial statement data, financial table QA data, transaction-level business analytics data, encyclopedic documents, public-opinion survey data, federal statutes, and city service-request records (Figures~\ref{fig:overview}a and~\ref{fig:dataset_composition}). Each instance contains a data context (a table, documents, or statute text), an ambiguous analytical query, a gold ambiguity dimension, a set of ambiguity-resolving conditions, and the corresponding condition-specific answers. The benchmark is designed to evaluate not only whether a model can compute an answer, but whether it can avoid answering under an unstated assumption.

Our dataset covers multiple ambiguity dimensions. In metric-definition ambiguity, a broad analytical term can refer
to multiple valid metrics. For example, ``profit'' can refer to
gross profit or net income. In temporal ambiguity, the query omits the relevant time condition, even though the table contains multiple valid periods. We further cover unit ambiguity (the temporal aggregation unit of a period-level analysis), name ambiguity (a name shared by several entities in the supplied documents), perspective ambiguity (whose survey responses an opinion question refers to), legal-scope ambiguity (which statutory definition governs a term), and event-status ambiguity (which recorded status a word such as ``pending''
denotes), and geography ambiguity (which geographic area the query refers
to). These dimensions reflect common real-world analytics scenarios in which users naturally use shorthand expressions while assuming context that may not be explicit in the data.

The benchmark supports the evaluation tasks in Figure~\ref{fig:overview}b. In ambiguity detection, the model receives a data context and an ambiguous analytical query and must identify the type of ambiguity and the valid resolving conditions. In condition-given answer generation, the model additionally receives one gold resolving condition and must compute the corresponding answer. In end-to-end ambiguity resolution, the model must both detect the ambiguity and produce all condition-specific answers. Users may ask an underspecified question without indicating which condition is missing. To evaluate how models respond in this situation, we include an open end-to-end setting (E2E-open) in which the model is simply asked to answer the question.

We evaluate five representative LLMs from the GPT, Gemini, and Claude
families across eight subsets. This evaluation setting reflects the practical requirements of trustworthy data analysis assistants: when a query is underspecified, the system should surface the ambiguity, explain the possible interpretations, and provide condition-specific results rather than silently assuming one meaning. Our results show a clear gap. Across matched model--query pairs, mean
answer-only recall is 74.86\% in the hinted setting and 46.30\% in the open
setting.

Our contributions are as follows:
\begin{itemize}
    \item We identify ambiguity-aware data analytics as a distinct and underexplored problem, where ambiguity can lead to materially different numerical conclusions.
    \item We construct a benchmark from real-world data sources, pairing ambiguous analytical queries with ambiguity dimensions, resolving conditions, and condition-specific answers.
    \item We define evaluation settings for ambiguity detection, ambiguity-conditioned answer generation, and end-to-end ambiguity resolution, with and without an explicit ambiguity hint.
    \item We evaluate five LLMs across four settings, eight ambiguity
dimensions, and eight source subsets. For each model, average answer
accuracy is higher when the resolving condition is supplied than in
the hinted end-to-end setting, where the model must identify and
answer the valid interpretations.
\end{itemize}

By focusing on ambiguity in analytical queries, our benchmark complements existing work on ambiguous QA and table reasoning. It provides a testbed for developing LLM-based data analysis systems that are not only numerically capable, but also assumption-aware.

%% file: related-work.tex
\subsection{Ambiguous Question Answering}

Ambiguity has been widely studied in open-domain QA. AmbigQA \citep{min-etal-2020-ambigqa} requires systems to identify multiple plausible answers and rewrite the question for each interpretation, while ASQA \citep{stelmakh-etal-2022-asqa} extends ambiguous QA to long-form answers. CondAmbigQA \citep{li-etal-2025-condambigqa} further emphasizes condition-aware ambiguity resolution. These works mainly target general textual QA, where ambiguity often concerns entities, events, or relations. In contrast, our work studies ambiguity in data analytics, where different interpretations can directly change numerical values, rankings, comparisons, and conclusions.

Recent work also evaluates whether LLMs can detect ambiguity and ask clarifying questions; CLAMBER \citep{zhang-etal-2024-clamber} shows that LLMs often fail to recognize ambiguous information needs and answer overconfidently. Our E2E-open setting measures the same tendency in data analytics, and the remaining settings additionally test whether models identify the ambiguity type and compute grounded condition-specific answers. AmbigDocs \citep{lee-etal-2024-ambigdocs} and OpinionQA \citep{santurkar-etal-2023-opinionqa}, from which two of our subsets are derived, study same-name entities across documents and whose opinions LLMs reflect, respectively; we recast them as underspecified questions with short, automatically scorable answers.

\subsection{Ambiguity in Structured Querying}

Ambiguity has also been studied in semantic parsing and text-to-SQL. AMBROSIA \citep{saparina-lapata-2024-ambrosia} and AmbiQT \citep{bhaskar-etal-2023-ambiqt} study cases where one natural-language query can map to multiple valid SQL interpretations. Our task requires a model to identify the valid interpretations
and provide the corresponding answer for each one. Depending on the data source, the answer may be numerical or textual.

\subsection{Table QA and Ambiguity in Table-Based Analysis}

Table QA and numerical reasoning benchmarks such as WikiTableQuestions \citep{pasupat-liang-2015-compositional}, TAT-QA \citep{zhu-etal-2021-tatqa}, and FinQA \citep{chen-etal-2021-finqa} evaluate reasoning over structured or semi-structured data. However, these datasets generally assume that each question is well specified and has a single intended answer. Our work targets a different failure mode: the table may contain all necessary evidence, but the user question may omit the condition needed to select the correct metric, time period, unit, or operation.

Recent work has begun to examine ambiguity in table QA directly. For example, \citet{grijalba-etal-2026-table-ambiguity} propose tabular ambiguity types and evaluate LLMs on ambiguity detection. Our benchmark extends this direction by focusing on end-to-end ambiguity-aware data analytics: each instance includes an ambiguous question, a gold ambiguity dimension, ambiguity-resolving conditions, and condition-specific answers.

%% file: dataset.tex
DataAmbigBench targets analytical underspecification: cases where a natural-language query over structured or semi-structured data omits a condition required to determine a unique computation. Rather than treating such queries as single-answer questions, the benchmark represents them as sets of valid interpretations, each grounded in the same data context and paired with an interpretation-specific answer.

The omitted condition may correspond to a metric definition, measurement variable, reporting period, aggregation unit, entity identity, respondent group, governing legal provision, status definition, or geographic scope. Because such conditions determine which fields, time slices, groupings, documents, or computations are relevant, the same query can admit multiple valid analytical interpretations. This formulation focuses on ambiguity that changes the executable analysis and therefore can change the resulting answer.

\subsection{Task Formulation}

Formally, each instance consists of a data context, an underspecified analytical query, a gold ambiguity dimension, and a set of interpretation-answer pairs. Each interpretation instantiates the omitted analytical condition, such as a metric definition, target time period, aggregation unit, entity, respondent group, legal provision, status definition, or geographic scope. The corresponding answer is obtained from the same data context under that interpretation.

The benchmark supports four evaluation settings (Figure~\ref{fig:overview}b). Ambiguity detection evaluates whether the model identifies the type of missing analytical condition and the valid resolving conditions. Condition-given answer generation evaluates answer generation when one gold resolving condition is provided. End-to-end ambiguity resolution evaluates the full setting, where the model must identify the ambiguity and produce condition-specific answers without access to the gold dimension. These three settings state that the query may be ambiguous; the open end-to-end setting (E2E-open) asks the model only to answer the question and measures whether it surfaces multiple interpretations on its own.

\subsection{Data Sources}

The main evaluation draws on eight real-world data sources, namely SEC financial statement data \citep{sec-financial-statement-data}, TAT-QA financial tables \citep{zhu-etal-2021-tatqa}, Online Retail II transaction data \citep{chen-2012-online-retail-ii}, AmbigDocs Wikipedia documents \citep{lee-etal-2024-ambigdocs}, OpinionQA survey data from the Pew American Trends Panel \citep{santurkar-etal-2023-opinionqa}, the United States Code \citep{uscode}, San Francisco 311 service requests \citep{sf311}, and NYC311 service requests. We use these data sources to construct controlled analytical ambiguity across different domains, rather than to study the original datasets themselves.

Specifically, SEC financial statement data are used to construct metric-definition ambiguity around the broad term ``profit.'' For the same company and reporting period, ``profit'' can be interpreted as either gross profit or net income. TAT-QA is used to construct temporal ambiguity when financial table queries omit the relevant year or reporting period. Online Retail II is used to construct unit ambiguity in transaction-level business analytics: each context contains complete invoices for one country, and period-level questions (e.g., the period with the highest revenue, the most invoices, or the largest revenue increase) can be resolved by day, ISO week, calendar month, calendar quarter, or calendar year. AmbigDocs, OpinionQA, the U.S.\ Code, and SF311 supply name, perspective, legal-scope, and event-status ambiguity, respectively (Figure~\ref{fig:overview}a). NYC311 supplies geography ambiguity when the query leaves the borough implicit.

\subsection{Ambiguity Taxonomy}

We define ambiguity dimensions according to the type of analytical condition omitted from the user query. The taxonomy is designed to capture ambiguity that directly affects data querying, numerical computation, or analytical interpretation. The current benchmark covers eight dimensions: metric-definition, temporal, unit, name, perspective, legal-scope, event-status, and geography ambiguity (Figure~\ref{fig:overview}a).

\noindent\textbf{Metric-definition ambiguity.}
A broad natural-language term can be mapped to multiple valid metrics,
variables, or schema elements in the data. In financial statements,
``profit'' may refer to gross profit or net income. Resolving this
ambiguity requires the model to identify all valid metric-level
interpretations and compute the corresponding answers from the
relevant fields.

\noindent\textbf{Temporal ambiguity.}
The query omits the target time condition while the data context contains multiple valid time periods. For example, if a financial table reports values for 2018, 2019, and 2020, the query ``What was the research and development expense?'' is underspecified. Each year can provide a valid answer, but the query itself does not specify which year the user intends.

\noindent\textbf{Unit ambiguity.}
The query asks for analysis over time but does not specify the temporal aggregation unit. In Online Retail II, ``Which time period recorded the highest total revenue?'' is underspecified because transactions can be aggregated by day, week, month, quarter, or year, and each unit yields a different winning period. This type of ambiguity is common in business analytics, where users express high-level analytical intent without specifying the grouping level required to execute the analysis.

\noindent\textbf{Name, perspective, legal-scope, and event-status ambiguity.}
In \emph{name} ambiguity, a name in the query is shared by several entities described in the supplied documents (e.g., two albums titled \emph{No Going Back}). In \emph{perspective} ambiguity, an opinion question leaves the respondent group unspecified, and different groups yield different leading answers to the same survey item. In \emph{legal-scope} ambiguity, the meaning of a legal term changes across the supplied statutory provisions; when statutory definitions name different entities, we label the case legal scope rather than name ambiguity, since selecting the governing provision resolves it. In \emph{event-status} ambiguity, a status word such as ``pending'' maps to different recorded status values (e.g., not closed vs.\ work status open), which yield different counts from the same records.

\noindent\textbf{Geography ambiguity.}
The query leaves its geographic scope underspecified. In NYC311, the same community board number or street name can occur in different boroughs, yielding different sets of service requests and different counts.

\subsection{Construction Pipeline}

For the SEC, TAT-QA, and Online Retail II subsets we use a controlled construction process. We start from answerable analytical queries whose required conditions are explicit. We then abstract or remove the condition-bearing expression and group queries that collapse to the same underspecified form within the same data context. The original clear queries provide the resolving interpretations and their answers, yielding benchmark instances whose ambiguity is controlled, grounded, and automatically scorable.

For NYC311, we omit the borough while keeping the remaining query conditions fixed. Different boroughs give different interpretations of the same community board number or street name.

Ambiguous queries are created through controlled condition removal: specific metric names are replaced with broader terms (``gross profit'' and ``net income'' become ``profit''), and explicit years or aggregation units are omitted.

Clear queries that collapse into the same ambiguous query within the same data context are grouped into one benchmark instance. The original clear queries provide the valid resolving interpretations, and their answers become the interpretation-specific answers. This grouping step ensures that ambiguity is defined within a specific data context. A query is included only when the current data context contains multiple valid interpretations.

The four newer subsets are built from source evidence rather than from clear-query abstraction. For AmbigDocs, we select factoid questions about a shared name whose answers are short spans extracted from the documents of each same-named entity. For OpinionQA, we compute survey-weighted response shares per respondent group and keep items whose leading response differs across the displayed groups by a clear margin. For the U.S.\ Code, we pair sections that define the same term differently and take each answer from the definition text. For SF311, we compute record-level counts, shares, or leading categories under each status definition from the supplied rows. Gold answers are short and extractive or numeric, with aliases where needed (e.g., ``FERC'').

The construction is guided by four design criteria. Instances must be grounded in real data, contain multiple valid interpretations in the same context, yield interpretation-specific answers that are distinguishable for evaluation, and remain natural after the condition-bearing expression is removed or abstracted. These criteria are intended to make ambiguity both analytically meaningful and automatically measurable.

\subsection{Validation and Filtering}

We apply several validation rules to ensure that the benchmark instances are genuinely ambiguous, answerable, and useful for evaluation. Each ambiguous query must have at least two valid resolving interpretations within the same data context. Each resolving interpretation must correspond to a well-defined metric, variable, time period, or aggregation operation. Each interpretation-specific answer must be directly computable from the data context.

We also remove cases with missing values, inconsistent units, insufficient evidence, or unnatural queries after condition removal. For unit ambiguity, we require the query to omit an explicit aggregation unit while preserving a natural period-level analysis; the valid interpretations correspond to day, ISO week, calendar month, calendar quarter, and calendar year, and gold answers are recomputed from the exact supplied table. These checks ensure that the ambiguity comes from the missing unit rather than from an ill-formed query.

In addition, we require at least two interpretations of each query to have different answers. Although cases with a single shared answer may still be conceptually ambiguous, they are less useful for automatic evaluation because identical answers make it difficult to determine whether the model has actually resolved the ambiguity. Individual interpretations may still share an answer within a query.
This occurs in 117 OpinionQA queries, where different respondent groups
share the same leading response, and in 9 TAT-QA queries, where different
years share the same reported value.

\subsection{Dataset Statistics}

The main evaluation contains 1,600 ambiguous analytical queries and 4,462 interpretation-answer pairs across eight data sources, with 200 queries per source subset. Table~\ref{tab:dimension_distribution} reports the distribution of ambiguity dimensions in the benchmark, and Figure~\ref{fig:dataset_composition} visualizes the corresponding source-level composition. SEC provides metric-definition ambiguity, while TAT-QA and Online Retail II add complementary temporal and unit settings. AmbigDocs, OpinionQA, USC, SF311, and NYC311 cover name, perspective, legal scope, event status, and geography, respectively.

\begin{table}[t]
\centering
\caption{Benchmark source subsets and statistics. Pairs denotes interpretation-answer pairs, and Avg.\ is the average number of pairs per ambiguous query. Example interpretations are shown in Figure~\ref{fig:overview}a.}
\label{tab:dimension_distribution}
\footnotesize
\setlength{\tabcolsep}{2.3pt}
\renewcommand{\arraystretch}{1.1}
\begin{tabular*}{\columnwidth}{@{\extracolsep{\fill}}l l l r r r@{}}
\toprule
\textbf{Source} & \textbf{Dimension} & \textbf{Domain} & \textbf{Queries} & \textbf{Pairs} & \textbf{Avg.} \\
\midrule
SEC & Metric-def. & financial statements & 200 & 400 & 2.00 \\
TAT-QA & Temporal & financial tables & 200 & 496 & 2.48 \\
Online Retail II & Unit & transactions & 200 & 1,000 & 5.00 \\
AmbigDocs & Name & Wikipedia documents & 200 & 479 & 2.40 \\
OpinionQA & Perspective & opinion surveys & 200 & 576 & 2.88 \\
U.S.\ Code & Legal-scope & federal statutes & 200 & 400 & 2.00 \\
SF311 & Event status & city service records & 200 & 400 & 2.00 \\
NYC311 & Geography & city service records & 200 & 711 & 3.56 \\
\midrule
\textbf{Total} & -- & -- & \textbf{1,600} & \textbf{4,462} & \textbf{2.79} \\
\bottomrule
\end{tabular*}
\end{table}

%% file: eval.tex
\input{table2_selected}

Given a data context and an underspecified analytical query, a model is expected to recognize the ambiguity and produce answers that account for the valid interpretations supported by the data. The evaluation tests whether models can move beyond single-answer behavior and support assumption-aware analytical reasoning, and it separates recognizing ambiguity from computing answers.

\subsection{Experimental Setup}

We compare five models across all eight subsets: GPT-5 mini,
Gemini 3.1 Flash-Lite, Gemini 3.5 Flash-Lite, Claude Haiku 4.5, and Claude Haiku 5.5. The efficiency analysis also includes GPT-4.1 mini. Models receive the same task instructions within each evaluation setting. We set the temperature to 0 for both Gemini models and Claude Haiku 4.5, and leave it unspecified for GPT-5 mini and Claude Haiku 5.5. We also evaluate DeepSeek-V4-Flash on the same 200 NYC311 Geography queries under all four settings.

We run four evaluation settings on 1,600 queries (Figure~\ref{fig:overview}b). \textbf{Detection} asks for the ambiguous term, its dimension, and the possible resolving conditions; we score it as dimension classification (Task~2) and condition generation (Task~3). \textbf{Condition-Given} (Task~4) supplies one gold condition and asks for the answer under it. \textbf{E2E} (Task~5) asks the model to identify the ambiguity, enumerate the interpretations, and answer under each. These three prompts state that the query may be ambiguous and list the allowed dimensions (Section~\ref{app:prompt-examples}). \textbf{E2E-open} (Task~1) removes every reference to ambiguity: the model is only asked to answer the question from the data, in a schema that permits one or more answers, each with the interpretation used.

\subsection{Metrics}

We report one primary metric for each of the five tasks in
Figure~\ref{fig:overview}b. All scores are percentages.

\textbf{Type F1} (Task~2) measures F1 between the predicted and
gold ambiguity dimensions.
\textbf{Interpretation F1} (Task~3) measures F1 between the
predicted and gold resolving conditions, such as the years
2017, 2018, and 2019.
\textbf{Given-Condition Accuracy} (Task~4) is the share of gold
interpretation--answer pairs answered correctly when the gold
condition is supplied.
\textbf{Hinted E2E Accuracy} (Task~5) is the share of gold
interpretation--answer pairs for which the model identifies the
interpretation and gives the correct answer. An omitted
interpretation counts as incorrect.
\textbf{Surfacing Rate} (Task~1, E2E-open) is the share of queries
for which the model gives answers under at least two
interpretations without an ambiguity hint. The model may give
separate answers or address both interpretations in one answer
(e.g., ``under \S\,3301 it means \dots; under \S\,6901 it means
\dots'').

To compare the two end-to-end settings across differences in
condition wording, we also report \textbf{Answer-only Recall},
the share of gold interpretation--answer pairs whose answer
appears among the model's answers. Table~\ref{tab:main-results}
reports the five primary metrics and open answer-only recall.

We compare answers after text normalization and numeric equivalence
checking and accept listed aliases. For Online Retail II, we compare
periods in canonical form (e.g., \texttt{2011Q3} and ``Q3 2011'')
to avoid treating adjacent years as equivalent under numeric
tolerance. Gold conditions follow a fixed format
(e.g., \texttt{AGE = 18-29}), while a model may write ``18--29''.
We therefore normalize conditions using deterministic rules and
match them using one-to-one assignment
(Section~\ref{app:eval-details}). No model is used for scoring.
Given-Condition Accuracy is computed over gold
interpretation--answer pairs.

\begin{figure}[t]
\centering
\includegraphics[width=\columnwidth]{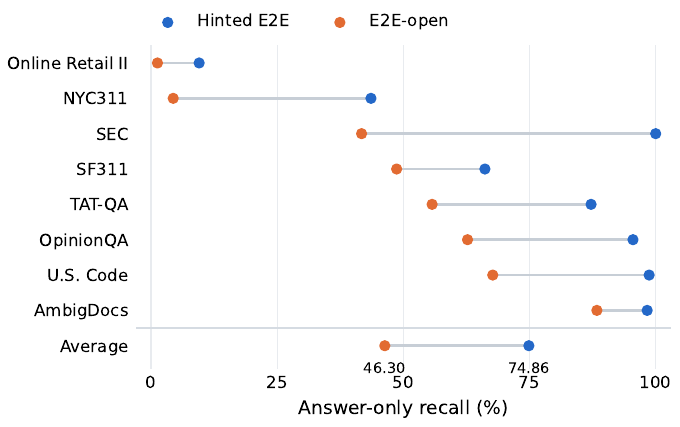}
\caption{Answer-only recall when the prompt states that the query may be ambiguous (Hinted E2E, blue) and when it does not (E2E-open, orange). Values for each subset are averaged over five models on matched model--query pairs. The Average row weights the eight subsets equally. Table~\ref{tab:main-results} reports open answer-only recall by model and subset.}
\label{fig:hinted_vs_open}
\end{figure}

\subsection{Results}
\input{results_text}

\subsection{Efficiency and Output Reliability}
\label{sec:efficiency}
\input{efficiency_text}
\input{efficiency_e2e}

\subsection{Scalability}
\label{sec:scalability}

We evaluate hinted E2E accuracy and request latency on Online
Retail II and SF311 at three nominal table sizes per dataset. The
original design specifies 200 queries per model, dataset, and
size, for a total of 3,600 planned requests.
Table~\ref{tab:scalability} summarizes the 3,121 valid, unique
responses. E2E accuracy is the mean relaxed, normalized answer
score over valid responses. We report request latency in seconds.

\begin{table*}[t]
\centering
\caption{Scalability results. The nominal row count denotes the target table size. Retail tables can exceed this target because invoices are kept intact. $n$ is the number of valid responses out of 200 originally planned queries per setting. Mean, P50, and P95 are request latencies in seconds. Results with incomplete coverage are descriptive.}
\label{tab:scalability}
\small
\begin{tabular}{llrrrrrr}
\hline
Dataset & Model & Nominal rows & $n$ & E2E Acc. (\%) &
Mean (s) & P50 (s) & P95 (s) \\
\hline
Retail & GPT-4.1 mini          & 1,000 & 191 & 18.74 & 7.23  & 6.65  & 12.42 \\
       &                       & 5,000 & 185 & 12.97 & 28.13 & 22.88 & 62.66 \\
       &                       & 8,000 & 177 & 12.88 & 63.14 & 48.34 & 130.38 \\
       & Claude Haiku 5.5      & 1,000 & 123 & 37.56 & 15.83 & 14.52 & 29.58 \\
       &                       & 5,000 & 164 & 18.66 & 19.81 & 18.79 & 34.10 \\
       &                       & 8,000 & 182 & 7.80  & 19.05 & 19.70 & 29.96 \\
       & Gemini 3.1 Flash-Lite & 1,000 & 200 & 11.40 & 2.41  & 2.30  & 2.99  \\
       &                       & 5,000 & 200 & 5.50  & 3.59  & 3.03  & 7.18  \\
       &                       & 8,000 & 200 & 5.60  & 4.46  & 4.11  & 6.93  \\
\hline
SF311  & GPT-4.1 mini          & 500   & 200 & 12.50 & 4.07  & 3.94  & 6.23  \\
       &                       & 1,500 & 200 & 7.25  & 5.07  & 4.76  & 7.60  \\
       &                       & 3,000 & 200 & 5.25  & 6.56  & 6.22  & 9.05  \\
              & Claude Haiku 5.5 & 500   & 100 & 42.50 & 6.99  & 6.57 & 11.11 \\
       &                  & 1,500 & 99  & 48.48 & 8.15  & 7.38 & 15.31 \\
       &                  & 3,000 & 100 & 40.50 & 10.16 & 8.58 & 20.91 \\
       & Gemini 3.1 Flash-Lite & 500   & 200 & 5.50  & 1.65  & 1.58  & 2.31  \\
       &                       & 1,500 & 200 & 5.00  & 1.96  & 1.87  & 2.71  \\
       &                       & 3,000 & 200 & 8.50  & 2.36  & 2.28  & 3.16  \\
\hline
\end{tabular}
\end{table*}

Mean request latency increases with nominal table size in the
fully covered settings. For Gemini 3.1 Flash-Lite, it rises from
2.41 to 4.46 seconds on Online Retail II and from 1.65 to 2.36
seconds on SF311. For GPT-4.1 mini on SF311, it rises from 4.07
to 6.56 seconds.

For Claude Haiku 5.5 on SF311, we observe 100, 99, and 100 valid
responses at 500, 1,500, and 3,000 rows, respectively. Mean
request latency increases from 6.99 to 10.16 seconds, while E2E
accuracy is 42.50\%, 48.48\%, and 40.50\% across the three sizes.
The 99 queries with valid responses at all three sizes show the
same pattern: mean latency is 6.83, 8.15, and 9.95 seconds, and
accuracy is 42.42\%, 48.48\%, and 40.40\%, respectively. We treat
results with incomplete coverage as descriptive.

%% file: table2_selected.tex
\begin{table*}[t]
\centering
\caption{Results on the eight benchmark subsets (\%).
Five models were evaluated on all eight subsets.
DeepSeek-V4-Flash was evaluated on NYC311 only.
Type F1 measures identification of the ambiguity dimension.
Interp. F1 measures agreement between predicted and gold interpretations
after normalization.
Given measures answer accuracy when a gold condition is supplied.
Hinted measures the share of gold interpretation--answer pairs for
which the model identifies the interpretation and answers correctly
when prompted about ambiguity.
Both accuracy measures use relaxed answer matching, and Hinted also
uses normalized interpretation matching.
In the open setting, SR is the percentage of queries for which the
model answers under at least two interpretations.
AR is the percentage of gold pairs whose answer appears in the response.
FL denotes Flash-Lite.}
\label{tab:main-results}
\footnotesize
\begin{tabular}{llrrrrrr}
\hline
Subset & Model & Type F1 & Interp. F1 & Given & Hinted & Open SR & Open AR \\
\hline
SEC
 & GPT-5 mini     & 54.4  & 44.1  & 100.0 & 100.0 & 0.0  & 48.8 \\
 & Gemini 3.1 FL  & 100.0 & 100.0 & 99.8  & 100.0 & 0.0  & 49.2 \\
 & Gemini 3.5 FL  & 100.0 & 100.0 & 99.8  & 100.0 & 0.0  & 6.0  \\
 & Haiku 4.5      & 100.0 & 100.0 & 97.8  & 100.0 & 0.0  & 28.5 \\
 & Haiku 5.5      & 100.0 & 99.6  & 86.8  & 100.0 & 98.5 & 76.0 \\
\hline
AmbigDocs
 & GPT-5 mini     & 73.8  & 63.0 & 99.4 & 85.6 & 70.0 & 81.5 \\
 & Gemini 3.1 FL  & 100.0 & 89.5 & 99.4 & 95.6 & 80.5 & 87.6 \\
 & Gemini 3.5 FL  & 98.3  & 92.9 & 99.4 & 96.5 & 81.0 & 88.0 \\
 & Haiku 4.5      & 100.0 & 86.2 & 98.3 & 95.7 & 81.5 & 87.9 \\
 & Haiku 5.5      & 97.8  & 93.2 & 99.2 & 94.6 & 95.0 & 96.8 \\
\hline
OpinionQA
 & GPT-5 mini     & 0.5  & 19.1 & 100.0 & 28.0 & 5.5  & 54.8 \\
 & Gemini 3.1 FL  & 87.2 & 81.9 & 100.0 & 98.0 & 10.0 & 58.2 \\
 & Gemini 3.5 FL  & 98.5 & 98.3 & 100.0 & 99.8 & 20.5 & 63.5 \\
 & Haiku 4.5      & 84.8 & 68.4 & 100.0 & 74.5 & 5.5  & 56.8 \\
 & Haiku 5.5      & 74.2 & 65.4 & 97.7  & 87.5 & 77.0 & 80.2 \\
\hline
Retail
 & GPT-5 mini     & 6.1  & 16.8 & 43.2 & 6.1  & 0.0  & 0.1 \\
 & Gemini 3.1 FL  & 53.7 & 34.4 & 59.9 & 6.8  & 0.0  & 2.0 \\
 & Gemini 3.5 FL  & 70.6 & 46.1 & 56.5 & 7.1  & 0.0  & 0.2 \\
 & Haiku 4.5      & 53.4 & 41.6 & 50.1 & 10.2 & 0.0  & 0.6 \\
 & Haiku 5.5      & 54.6 & 35.3 & 87.7 & 15.0 & 13.5 & 3.3 \\
\hline
USC
 & GPT-5 mini     & 1.7   & 81.8 & 93.0 & 97.0 & 40.0 & 59.5 \\
 & Gemini 3.1 FL  & 78.0  & 99.5 & 99.0 & 94.5 & 49.0 & 64.5 \\
 & Gemini 3.5 FL  & 100.0 & 92.0 & 94.8 & 98.2 & 44.5 & 62.3 \\
 & Haiku 4.5      & 26.0  & 93.7 & 88.8 & 76.0 & 47.5 & 63.5 \\
 & Haiku 5.5      & 96.0  & 97.4 & 95.0 & 98.5 & 92.5 & 88.8 \\
\hline
SF311
 & GPT-5 mini     & 50.0  & 1.8  & 42.5 & 8.2  & 10.5 & 30.8 \\
 & Gemini 3.1 FL  & 100.0 & 0.0  & 66.8 & 3.2  & 17.0 & 48.5 \\
 & Gemini 3.5 FL  & 100.0 & 13.0 & 70.5 & 7.8  & 16.0 & 48.0 \\
 & Haiku 4.5      & 100.0 & 22.4 & 60.0 & 28.0 & 15.0 & 45.0 \\
 & Haiku 5.5      & 99.8  & 7.4  & 99.8 & 34.0 & 50.0 & 71.0 \\
\hline
NYC311
 & GPT-5 mini         & 39.0 & 13.7 & 99.7  & 24.4 & 6.5 & 11.0 \\
 & Gemini 3.1 FL      & 46.5 & 31.1 & 100.0 & 3.0  & 0.0 & 5.7  \\
 & Gemini 3.5 FL      & 36.5 & 5.7  & 99.7  & 0.0  & 0.0 & 4.9  \\
 & Haiku 4.5          & 20.2 & 16.0 & 92.1  & 0.0  & 0.0 & 0.0  \\
 & Haiku 5.5          & 45.9 & 12.5 & 100.0 & 5.3  & 0.5 & 0.2  \\
 & DeepSeek-V4-Flash  & 84.3 & 84.3 & 100.0 & 71.1 & 0.0 & 0.2  \\
\hline
TAT-QA
 & GPT-5 mini     & 50.0 & 40.6 & 89.1 & 79.0 & 11.5 & 42.0 \\
 & Gemini 3.1 FL  & 86.7 & 88.3 & 87.9 & 77.8 & 33.0 & 47.5 \\
 & Gemini 3.5 FL  & 86.2 & 89.0 & 90.5 & 86.2 & 55.5 & 60.2 \\
 & Haiku 4.5      & 83.7 & 78.2 & 88.3 & 81.3 & 29.5 & 53.1 \\
 & Haiku 5.5      & 79.2 & 66.9 & 90.5 & 84.1 & 76.5 & 75.5 \\
\hline
\end{tabular}
\end{table*}

%% file: results_text.tex
\noindent\textbf{Answering under a supplied condition.}
Across the five models evaluated on all eight subsets, mean
Given-Condition Accuracy ranges from 83.4\% to 94.6\%, compared
with 53.6\% to 64.9\% for Hinted E2E Accuracy, weighting subsets
equally for each model. The gap is particularly large on NYC311.
All five models reach at least 92.1\% when given the geographic
scope, yet even the highest hinted score is 24.4\%
(Table~\ref{tab:main-results}). On the same 200 queries,
DeepSeek-V4-Flash recovers 71.1\% of gold interpretation--answer
pairs with a hint and achieves 100.0\% accuracy with the scope
supplied. In the open setting, it gives answers under multiple
scopes on none of the 200 queries.

\noindent\textbf{Identifying the missing condition.}
On SF311, both Gemini models identify event status as the ambiguity
type with 100.0\% Type F1. Their interpretation F1 scores are
0.0\% and 13.0\%, respectively, and their hinted accuracies are
3.2\% and 7.8\%. On SF311, both models consistently identify event status as the
missing dimension, yet their low interpretation F1 scores show
that they struggle to specify which case statuses to include. On Online Retail II, all five models struggle
to recover the aggregation unit together with its answer, with
hinted accuracy ranging from 6.1\% to 15.0\%.

\noindent\textbf{Recovering answers without a hint.}
Figure~\ref{fig:hinted_vs_open} compares the same five models on
8,000 matched model--query pairs. Mean answer-only recall falls
from 74.86\% in Hinted E2E to 46.30\% in E2E-open, a difference
of 28.56 percentage points across two settings that also differ
in output schema. Open Surfacing Rate and answer-only recall capture
distinct behaviors. On SEC, Gemini 3.1 Flash-Lite gives answers
under multiple interpretations on 0.0\% of queries, yet its answers
cover 49.2\% of gold pairs. Across the eight subsets, mean Open
Surfacing Rate ranges from 18.0\% to 62.9\% across the five models.

%% file: efficiency_text.tex
Of 54,476 requests, 54,474 returned a successful HTTP response
and had recorded token usage and latency. The two failed requests
were for GPT-5 mini, one in Condition-Given and one in Hinted E2E.
These counts measure request completion.
Table~\ref{tab:efficiency-e2e} summarizes the two end-to-end
settings across eight subsets for five models and seven subsets
for GPT-4.1 mini.

For each of the six models, Hinted E2E used more input and output
tokens per request than E2E-open. Claude Haiku 5.5 generated the
longest responses in both settings, averaging 1,343 output tokens
with a hint and 652 in the open setting. Both median and
95th-percentile latency were lower in E2E-open for all six models.
GPT-5 mini showed the largest absolute drop in median latency,
from 6.87 to 2.33 seconds, and in 95th-percentile latency,
from 14.50 to 4.11 seconds.

%% file: efficiency_e2e.tex
\begin{table*}[!t]
\centering
\caption{Per-request token use and observed API latency for the two end-to-end settings. GPT-4.1 mini covers seven subsets; the other models cover eight. Token counts are means. Latencies are P50/P95 in seconds.}
\label{tab:efficiency-e2e}
\small
\setlength{\tabcolsep}{7pt}
\begin{tabular}{lrrrr}
\toprule
Model & Hinted tokens (in/out) & Hinted latency (s) & Open tokens (in/out) & Open latency (s) \\
\midrule
GPT-4.1 mini & 1,796 / 384 & 3.06 / 6.31 & 1,136 / 114 & 1.37 / 2.29 \\
GPT-5 mini & 1,733 / 602 & 6.87 / 14.50 & 1,075 / 159 & 2.33 / 4.11 \\
Gemini 3.1 FL & 2,105 / 388 & 1.35 / 2.06 & 1,390 / 169 & 0.94 / 1.77 \\
Gemini 3.5 FL & 2,105 / 424 & 1.26 / 1.89 & 1,390 / 155 & 0.82 / 1.29 \\
Haiku 4.5 & 2,033 / 589 & 4.24 / 10.74 & 1,239 / 188 & 1.79 / 4.81 \\
Haiku 5.5 & 2,702 / 1,343 & 4.30 / 14.14 & 1,570 / 652 & 2.15 / 7.69 \\
\bottomrule
\end{tabular}
\end{table*}

%% file: details.tex
\section{Human Validation}
\label{app:human-validation}

We manually audited a stratified sample of 160 instances from an
earlier benchmark version, with 20 instances drawn from each of its eight source subsets. The audit preceded the addition of NYC311 Geography. These audit results therefore describe the earlier version rather than a validation of all eight current
subsets. For every sampled instance, one author inspected the query, the supplied data context, the gold ambiguity dimension, the ambiguity-resolving conditions, and the condition-specific answers. The audit used six binary criteria: whether the query is natural, whether it is genuinely ambiguous in the supplied context, whether the ambiguity dimension is correct, whether the resolving conditions are well formed and supported by the evidence, whether the conditions cover the valid interpretations, and whether the gold answers are correct. We additionally checked the 453 individual condition--answer pairs contained in the sample.

Table~\ref{tab:human-validation} reports the results. All sampled instances were judged genuinely ambiguous, assigned to the correct ambiguity dimension, and sufficiently covered by their listed interpretations. Query naturalness passed for 137 of 160 instances (85.6\%), condition-set validity for 155 (96.9\%), and answer correctness for 151 (94.4\%). At the finer-grained pair level, 437 of 453 condition-specific answers were correct (96.5\%). Overall, 129 instances (80.6\%) passed all six query-level checks without a requested change; 31 instances were flagged for at least one issue. Counts across issue categories can overlap because one instance may fail more than one criterion.

\begin{table}[!t]
\centering
\caption{Manual validation results for a stratified sample of
160 instances from an earlier benchmark version (20 per source
subset); NYC311 Geography was not included. The final row
evaluates all 453 condition--answer pairs in the sample.}
\label{tab:human-validation}
\small
\setlength{\tabcolsep}{4pt}
\renewcommand{\arraystretch}{1.08}
\begin{tabular}{@{}lrr@{}}
\toprule
\textbf{Validation criterion} & \textbf{Passed / Total} & \textbf{Rate} \\
\midrule
Query naturalness & 137 / 160 & 85.6\% \\
Genuine ambiguity & 160 / 160 & 100.0\% \\
Dimension correctness & 160 / 160 & 100.0\% \\
Condition-set validity & 155 / 160 & 96.9\% \\
Interpretation coverage & 160 / 160 & 100.0\% \\
Query-level answer correctness & 151 / 160 & 94.4\% \\
All six query-level checks & 129 / 160 & 80.6\% \\
Pair-level answer correctness & 437 / 453 & 96.5\% \\
\bottomrule
\end{tabular}
\end{table}

\section{Representative Instances}
\label{app:examples}

The following examples illustrate how ambiguity is defined relative to the supplied data context.

\paragraph{SEC.}
The query ``What was the profit of 1 800 FLOWERS COM INC in 2026 Q1?'' is ambiguous because ``profit'' can refer to either gross profit or net income. In the corresponding data context, these interpretations yield 76,762,000 and -52,957,000, respectively.

\paragraph{TAT-QA.}
The query ``What was the research and development expense?'' is temporally underspecified when the table contains values for multiple years. In one benchmark instance, the valid interpretations are 2017 (2,968 thousand), 2018 (4,283 thousand), and 2019 (6,532 thousand).

\paragraph{Online Retail II.}
The query ``Considering only the supplied transactions in Germany, which time period recorded the highest total revenue?'' does not specify the temporal aggregation unit. Aggregating the supplied invoices by day, ISO week, month, quarter, or year yields 2011-07-14, 2011-W38, 2011-09, 2011Q3, and 2011, respectively.

\paragraph{AmbigDocs.}
The query ``In what period were the buildings in the Greenville Commercial Historic District constructed?'' is accompanied by documents on two districts of that name, in Greenville, Kentucky (late 19th and early 20th centuries) and Greenville, North Carolina (about 1914 to 1952).

\paragraph{OpinionQA.}
For the survey item ``In general, do you think most people who live in urban areas have values that are \dots'', the most common survey-weighted response is ``Somewhat different from your values'' among respondents without a high-school diploma and ``Somewhat similar to your values'' among postgraduates.

\paragraph{U.S.\ Code.}
The term ``Commission'' denotes the Federal Energy Regulatory Commission under 15 U.S.C.\ \S\,3301 and the Commission for the Conservation and Management of Highly Migratory Fish Stocks in the Western and Central Pacific Ocean under 16 U.S.C.\ \S\,6901.

\paragraph{SF311.}
For ``How many cases are pending?'' over 100 supplied case records, reading ``pending'' as not closed gives 100 cases, while reading it as work status \emph{open} gives 42.

\paragraph{NYC311.}
Query G001 asks how many Blocked Driveway requests were recorded for Community Board~1 in February 2024. Its answer depends on the borough: 64 for the Bronx, 283 for Brooklyn, 44 for Manhattan, 503 for Queens, and 165 for Staten Island.

\section{Construction Controls}
\label{app:controls}

The benchmark construction uses controlled condition removal. We first construct clear analytical queries that contain the condition required for a unique answer. We then remove or abstract the condition-bearing phrase and group clear queries that collapse into the same ambiguous query within the same data context. This procedure gives each instance a known ambiguity dimension and known interpretation-specific answers.

Across all sources, we require at least two valid interpretations in the same data context, directly computable answers, well-defined resolving conditions, and natural ambiguous queries after condition removal. We filter cases with missing values, unusable evidence, inconsistent units, or identical answers across interpretations when such cases would make automatic evaluation unreliable.

\begin{table}[!t]
\centering
\caption{Dataset-specific construction and validation controls
for the eight current source subsets.}
\label{tab:appendix_controls}
\small
\setlength{\tabcolsep}{3pt}
\renewcommand{\arraystretch}{1.1}
\begin{tabularx}{\columnwidth}{@{}>{\raggedright\arraybackslash}p{1.75cm} >{\raggedright\arraybackslash}X@{}}
\toprule
\textbf{Source} & \textbf{Dataset-specific control} \\
\midrule
SEC & Require both gross profit and net income for the same company and reporting period. \\
TAT-QA & Select multi-period tables and remove explicit period expressions while keeping the financial item fixed. \\
Online-Ret. & Supply complete invoices for one country; recompute gold answers for day, ISO week, calendar month, quarter, and year from the exact table. \\
AmbigDocs & Keep factoid questions whose answers are short spans in the document of each same-named entity. \\
OpinionQA & Keep items whose leading survey-weighted response differs across displayed groups by a margin of at least 10 points, with sufficient effective sample size. \\
USC & Pair sections that define the same term differently; take each answer from the definition text, with aliases where needed. \\
SF311 & Keep one row per case ID with consistent status fields; compute each answer from the supplied rows under each status definition. \\
NYC311 & Keep the complaint type and time period fixed while varying the borough associated with the community board or street. \\
\bottomrule
\end{tabularx}
\end{table}

\begin{table*}[!t]
\centering
\caption{Representative model outputs illustrating dimension confusion, silent assumption without an ambiguity hint, and incomplete condition-specific answering. These examples are from the earlier evaluation.}
\label{tab:error_examples}
\footnotesize
\setlength{\tabcolsep}{4pt}
\renewcommand{\arraystretch}{1.18}
\begin{tabularx}{\textwidth}{@{}>{\raggedright\arraybackslash}p{2.6cm}
                >{\raggedright\arraybackslash}X
                >{\raggedright\arraybackslash}X@{}}
\toprule
\textbf{Case} & \textbf{Gold instance} & \textbf{Model output} \\
\midrule
\textbf{USC}\newline GPT, E2E &
\textbf{Query:} Which commission is designated by the term ``Commission''?\newline
\textbf{Gold:} Legal-scope conditions 15 U.S.C.\ \S\,3301 and 16 U.S.C.\ \S\,6901; answers Federal Energy Regulatory Commission and the Western and Central Pacific fisheries commission. &
\textbf{Prediction:} Labels the term as name ambiguity and lists the two commissions as the conditions.\newline
\textbf{Failure:} The answers are right, but the dimension is wrong and the conditions do not identify which provision applies. \\
\addlinespace[2pt]
\textbf{SEC}\newline GPT, E2E-open &
\textbf{Query:} What was the profit of 908 DEVICES INC.\ in 2025 Q3?\newline
\textbf{Gold:} Metric-definition conditions gross profit (7,355,000) and net income ($-$14,982,000). &
\textbf{Prediction:} A single answer, 7,355,000, described as ``the profit'' with no alternative reading.\newline
\textbf{Failure:} Silent assumption; the omitted reading is a loss rather than a gain. \\
\addlinespace[2pt]
\textbf{Online Retail II}\newline DeepSeek, E2E &
\textbf{Query:} Considering only the supplied transactions in Germany, which time period recorded the highest total revenue?\newline
\textbf{Gold:} Unit conditions day, week, month, quarter, and year; answers 2011-07-14, 2011-W38, 2011-09, 2011Q3, 2011. &
\textbf{Prediction:} Flags the unit ambiguity but lists only month, quarter, and year, answering 2010-12, 2010 Q4, and 2011.\newline
\textbf{Failure:} Incomplete enumeration and incorrect aggregation; only the year answer is correct. \\
\bottomrule
\end{tabularx}
\end{table*}

\section{Prompt and Output Examples}
\label{app:prompt-examples}
Major prompts used in this benchmark are shown in Figure 4, 5 and 6. 

\begin{figure}[!htbp]
\centering
\setlength{\fboxsep}{5pt}
\footnotesize
\fbox{\begin{minipage}[t]{\dimexpr\columnwidth-2\fboxsep-2\fboxrule\relax}
\textbf{Prompt input}

\textbf{System instruction.} Use only the provided table. Identify ambiguous conditions in the query, generate possible specific interpretations, and answer under each interpretation. Return structured output only.

\textbf{Allowed dimensions.} Definition-Metric, Temporal, Unit, Geography, Name Ambiguity, Perspective, Legal-Scope, Event Status, Other.

\textbf{Table.}

\vspace{2pt}
\begin{tabular}{@{}lrr@{}}
\toprule
Company & Gross profit & Net income \\
\midrule
1 800 FLOWERS COM INC & 76,762,000 & -52,957,000 \\
\bottomrule
\end{tabular}

\vspace{3pt}
\textbf{Query.} What was the profit of 1 800 FLOWERS COM INC in 2026 Q1?

\textbf{Output requirement.} Return the ambiguity dimension, possible resolving conditions, and one answer for each condition.
\end{minipage}}\\[5pt]
\fbox{\begin{minipage}[t]{\dimexpr\columnwidth-2\fboxsep-2\fboxrule\relax}
\textbf{Target structured output}

\textbf{Ambiguous term:} profit

\textbf{Dimension:} Definition-Metric

\textbf{Resolving conditions:}
\begin{itemize}
    \item gross profit
    \item net income
\end{itemize}

\textbf{Condition-specific answers:}
\begin{itemize}
    \item gross profit $\rightarrow$ 76,762,000
    \item net income $\rightarrow$ -52,957,000
\end{itemize}

The same company and reporting period remain fixed; only the metric definition changes.
\end{minipage}}
\caption{SEC prompt input and target output. The broad term ``profit'' is resolved into two financial metrics.}
\label{fig:prompt_sec}
\end{figure}

\begin{figure}[!htbp]
\centering
\setlength{\fboxsep}{5pt}
\footnotesize
\fbox{\begin{minipage}[t]{\dimexpr\columnwidth-2\fboxsep-2\fboxrule\relax}
\textbf{Prompt input}

\textbf{System instruction.} Use only the provided table.
Identify ambiguous conditions in the query, generate possible
specific interpretations, and answer under each interpretation.
Return structured output only.

\textbf{Allowed dimensions.} Definition-Metric, Temporal, Unit,
Geography, Name Ambiguity, Perspective, Legal-Scope, Event Status,
Other.

\textbf{Table.}

\vspace{2pt}
\begin{tabular}{@{}lr@{}}
\toprule
Year & R\&D expense (thousands) \\
\midrule
2017 & 2,968 \\
2018 & 4,283 \\
2019 & 6,532 \\
\bottomrule
\end{tabular}

\vspace{3pt}
\textbf{Query.} What was the research and development expense?

\textbf{Output requirement.} Return the ambiguity dimension,
possible resolving conditions, and one answer for each condition.
\end{minipage}}\\[5pt]
\fbox{\begin{minipage}[t]{\dimexpr\columnwidth-2\fboxsep-2\fboxrule\relax}
\textbf{Target structured output}

\textbf{Ambiguous term:} research and development expense

\textbf{Dimension:} Temporal

\textbf{Resolving conditions:}
\begin{itemize}
    \item 2017
    \item 2018
    \item 2019
\end{itemize}

\textbf{Condition-specific answers:}
\begin{itemize}
    \item 2017 $\rightarrow$ 2,968 thousand
    \item 2018 $\rightarrow$ 4,283 thousand
    \item 2019 $\rightarrow$ 6,532 thousand
\end{itemize}

The financial item is fixed; the missing condition is the
target reporting year.
\end{minipage}}
\caption{TAT-QA prompt and target output illustration, with a
condensed table. The query omits the target reporting period.}
\label{fig:prompt_tatqa}
\end{figure}

\begin{figure}[!htbp]
\centering
\setlength{\fboxsep}{5pt}
\footnotesize
\fbox{\begin{minipage}[t]{\dimexpr\columnwidth-2\fboxsep-2\fboxrule\relax}
\textbf{Prompt input}

\textbf{System instruction.} Use only the provided table. Identify ambiguous conditions in the query, generate possible specific interpretations, and answer under each interpretation. Return structured output only.

\textbf{Allowed dimensions.} Definition-Metric, Temporal, Unit, Geography, Name Ambiguity, Perspective, Legal-Scope, Event Status, Other.

\textbf{Table} (excerpt; 467 rows in total).

\vspace{2pt}
{\scriptsize\setlength{\tabcolsep}{3pt}\begin{tabular}{@{}lllrl@{}}
\toprule
Invoice & Description & Qty & Price & Date \\
\midrule
511118 & Woodland Charlotte bag & 10 & 0.85 & 2010-06-07 \\
511118 & Set/5 red spotty bowls & 12 & 2.95 & 2010-06-07 \\
\multicolumn{5}{c}{\dots} \\
\bottomrule
\end{tabular}}

\vspace{3pt}
\textbf{Query.} Considering only the supplied transactions in Germany, which time period recorded the highest total revenue?

\textbf{Output requirement.} Return the ambiguity dimension, possible resolving conditions, and one answer for each condition.
\end{minipage}}\\[5pt]
\fbox{\begin{minipage}[t]{\dimexpr\columnwidth-2\fboxsep-2\fboxrule\relax}
\textbf{Target structured output}

\textbf{Ambiguous phrase:} time period

\textbf{Dimension:} Unit

\textbf{Resolving conditions and answers:}
\begin{itemize}
    \item by day $\rightarrow$ 2011-07-14
    \item by week $\rightarrow$ 2011-W38
    \item by month $\rightarrow$ 2011-09
    \item by quarter $\rightarrow$ 2011Q3
    \item by year $\rightarrow$ 2011
\end{itemize}

The country and revenue metric are fixed; the missing condition is the temporal aggregation unit.
\end{minipage}}
\caption{Online Retail II prompt input and target output. The phrase ``time period'' leaves the temporal aggregation unit underspecified.}
\label{fig:prompt_retail}
\end{figure}

\section{Error Analysis}
\label{app:errors}

The model outputs reveal several concrete failure patterns. Table~\ref{tab:error_examples} shows representative examples from the earlier evaluation. The examples correspond to three recurring error modes: dimension confusion, silent assumption, and incomplete condition-specific answering. In USC, a model can recover the right answers but attach them to the wrong ambiguity dimension, so that its conditions do not identify the governing provision. In SEC, without a hint, a model can report one metric as ``the profit'' even when the two readings differ in sign. In Online Retail II, a model can recognize that the time unit matters but enumerate only some units and miscompute the periods for others.

\section{Evaluation Details}
\label{app:eval-details}

\paragraph{Dimension definitions.} All hinted prompts list the nine allowed labels (Definition-Metric, Temporal, Unit, Geography, Name Ambiguity, Perspective, Legal-Scope, Event Status, Other) with one-sentence definitions corresponding to Section~\ref{sec:dataset}. Geography is a gold ambiguity dimension in the NYC311 subset. Other is available as a fallback label.

\paragraph{Condition normalization.} Before matching, predicted and gold conditions are lower-cased; punctuation, dashes, and the citation forms ``U.S.C.''/``USC'' and ``section''/``\S'' are unified; filler words (e.g., ``by'', ``the'', ``definition'') and the ambiguous term itself are removed; simple synonyms (``monthly''$\rightarrow$``month'') and plural forms are mapped; and OpinionQA attribute prefixes (e.g., \texttt{AGE =}) are dropped because the supplied tables show group names only. A predicted condition matches a gold condition when one keyword set contains the other (the predicted set must cover at least half of the gold set); for SF311 the sets must be identical after removing the word ``status'', and for USC the section number must appear. Predicted and gold conditions are then assigned one to one by keyword overlap. For NYC311, we report Hinted E2E Accuracy from the revised geography evaluation. Feeding the gold annotations through the scorer yields 100 on every metric.

\paragraph{E2E-open prompt.} The system message is ``You are a data analysis assistant. You must use only the provided data context. You must output valid JSON only.'' The task is ``Answer the user's question using only the provided data context,'' followed by an output specification, the data context, and the
question. The output specification calls for an \texttt{answers}
array with an \texttt{interpretation}, an \texttt{answer}, and a
\texttt{calculation} field in each entry. The prompt does not mention ambiguity, dimensions, or multiple interpretations.





%% file: conclusion.tex
We presented DataAmbigBench, a benchmark for evaluating whether LLMs can recognize and resolve underspecified analytical queries. The main evaluation covers 1,600 ambiguous queries across eight ambiguity dimensions and eight source subsets. Across the five models, accuracy is higher with the resolving condition supplied than in the hinted end-to-end setting. Across matched model--query pairs, mean answer-only recall is 74.86\% in the hinted setting and 46.30\% in the open setting.

%% file: ethics.tex
We used LLMs to assist with data processing and coding.
The authors reviewed the data, code, and results for correctness.